\documentclass[10pt,twocolumn,letterpaper]{article}

\usepackage[pagenumbers]{cvpr} 

\usepackage{fontawesome5}
\definecolor{snowblue}{RGB}{120,180,235}

\usepackage{amsmath,amsfonts,bm}

\def\eqref#1{equation~\ref{#1}}

\def\1{\bm{1}}

\DeclareMathAlphabet{\mathsfit}{\encodingdefault}{\sfdefault}{m}{sl}
\SetMathAlphabet{\mathsfit}{bold}{\encodingdefault}{\sfdefault}{bx}{n}

\definecolor{cvprblue}{rgb}{0.21,0.49,0.74}
\usepackage[pagebackref,breaklinks,colorlinks,allcolors=cvprblue]{hyperref}

\title{EgoAhead: Egocentric Human Motion Understanding with Joint Video--Motion Prediction}

\author{
Jingyang Ke$^{1,2}$\thanks{Work done during internships at Dolby Laboratories.} \quad You Zhang$^{1}$ \quad Weihan Li$^{2}$ \quad Yule Wang$^{2}$ \quad Anqi Wu$^{2}$ \quad Lie Lu$^{1}$ \\[2pt]
$^{1}$Dolby Laboratories \quad $^{2}$Georgia Institute of Technology
}

\begin{document}
\setcounter{footnote}{1}
\maketitle
\begin{abstract}
Understanding and anticipating human motion from egocentric observations is a key task for proactive AR/XR and embodied assistants. 
Existing egocentric behavior understanding models are typically trained only to describe the current motion, while methods that narrate the wearer’s future motion rely on precomputed 3D environment scene features, limiting their applicability in real-world settings. To address this gap, we introduce EgoAhead, a unified multimodal model trained jointly for motion narration and future video and pose prediction. EgoAhead extends a unified multimodal backbone with wearable pose and inertial inputs and a future-pose generation pathway, so that predicting future video frames and poses co-supervises a shared representation alongside language-based motion narration during training. At inference, the model can output language descriptions without generating video or pose tokens, preserving inference efficiency. EgoAhead outperforms baseline models on both current- and next-motion narration on the Nymeria benchmark and in zero-shot evaluation on Ego-Exo4D. Our findings demonstrate that multimodal generation supervision provides an effective way to strengthen egocentric behavior anticipation for wearable AI assistants.
\end{abstract}

\section{Introduction}
\label{sec:introduction}
Understanding and anticipating human motion from egocentric observations is essential for proactive extended reality (XR) and embodied AI assistants. Instead of waiting for explicit user prompts, an effective assistant must infer ongoing activity and forecast immediate downstream actions. While recognizing current behavior enables context-aware support and automated logging, short-term motion anticipation allows the system to act preemptively by cueing sequential task steps, warning of imminent hazards, or pre-fetching relevant information. Achieving this requires jointly decoding user intent from visual cues alongside other wearable sensing modalities such as body kinematics and inertial measurement units (IMUs). With recent progress in multimodal large language models (MLLMs) and video generative models, there is growing interest in adapting these models to understand and predict egocentric human behavior.

A common formulation of this problem is motion narration, which describes the wearer's motion in natural language. Existing models narrate the current motion from egocentric video and wearable motion signals~\citep{EgoLM, Ego4o}, in EgoLM jointly with current motion tracking. A recent work Ego3DLM~\citep{Ego3DLM} can output next-motion narration, though it requires precomputed semantic 3D scene features, limiting its applicability.

Concurrently, several works predict the wearer's future behavior with video generative models~\citep{PEVA, EgoControl, EgoTwin}. These methods rely on future-behavior references, such as future poses or future-motion descriptions, which a proactive wearable assistant would not have at inference time. EgoAgent~\citep{EgoAgent} and UniEgoMotion~\citep{UniEgoMotion} forecast from past observations alone, but their outputs are body-pose trajectories or latent visual features. None of these methods narrates the wearer's future behavior. 

\begin{table*}[t]
\centering
\caption{\textbf{Comparison of inputs and outputs.}
Dashes denote inputs or outputs not supported. Future motion denotes a future body pose trajectory.}
\label{tab:positioning}

\small
\setlength{\tabcolsep}{3pt}
\renewcommand{\arraystretch}{1.15}

\begin{tabular*}{\linewidth}{
    @{\extracolsep{\fill}}l cc ccc cccc@{}
}
\toprule
& \multicolumn{2}{c}{Observed inputs}
& \multicolumn{3}{c}{Additional conditioning}
& \multicolumn{4}{c}{Outputs} \\

\cmidrule(lr){2-3}
\cmidrule(lr){4-6}
\cmidrule(lr){7-10}

Method
& Video
& \shortstack{Pose/\\IMU}
& \shortstack{3D\\scene}
& \shortstack{Future\\motion}
& \shortstack{Future\\narration}
& \shortstack{Current\\narration}
& \shortstack{Future\\narration}
& \shortstack{Future\\motion}
& \shortstack{Future\\video} \\

\midrule

EgoLM
& $\checkmark$ & $\checkmark$
& -- & -- & --
& $\checkmark$ & -- & -- & -- \\

Ego4o
& $\checkmark$ & $\checkmark$
& -- & -- & --
& $\checkmark$ & -- & -- & -- \\

Ego3DLM
& $\checkmark$ & $\checkmark$
& $\checkmark$ & -- & --
& $\checkmark$ & $\checkmark$ & $\checkmark$ & -- \\

UniEgoMotion
& $\checkmark$ & $\checkmark$
& -- & -- & --
& -- & -- & $\checkmark$ & -- \\

EgoAgent
& $\checkmark$ & $\checkmark$ & -- & -- & -- & -- & -- & $\checkmark$ & -- \\

EgoTwin
& $\checkmark$ & $\checkmark$ & -- & -- & $\checkmark$ & -- & -- & $\checkmark$ & $\checkmark$ \\

PEVA
& $\checkmark$ & --
& -- & $\checkmark$ & --
& -- & -- & -- & $\checkmark$ \\

EgoControl
& $\checkmark$ & --
& -- & $\checkmark$ & --
& -- & -- & -- & $\checkmark$ \\

\midrule

\textbf{EgoAhead}
& $\checkmark$ & $\checkmark$
& -- & -- & --
& $\checkmark$ & $\checkmark$ & $\checkmark$ & $\checkmark$ \\

\bottomrule
\end{tabular*}
\end{table*}

Is it possible to leverage both the benefits of MLLMs and video generative models to learn a better representation that leads to better egocentric human behavior understanding for both current and future motions? In this work, we present EgoAhead, an egocentric behavior understanding model built on a Unified Multimodal Model (UMM) backbone, LANCE~\citep{Lance}, jointly trained with video-motion prediction in addition to the language narration task. Importantly, while joint training with pose and video generation helps improve narration, they remain optional at inference, enabling efficient deployment for behavior understanding. Table~\ref{tab:positioning} summarizes the inputs and outputs of EgoAhead
and existing methods.

We evaluate our approach on the Nymeria benchmark \citep{nymeria24, nymeriaplus26}, a standard large-scale dataset for multimodal egocentric motion understanding captured by Project Aria smart glasses \citep{projectaria}. Despite using a lightweight 3B backbone, EgoAhead
outperforms baseline models on both narration tasks, with baselines trained and evaluated under the same protocol. Controlled ablations further show that future-video supervision, future-pose supervision, and GRPO post-training each improve next-motion narration.

In summary, our key contributions are:

\begin{itemize}
                
    \item We introduce EgoAhead, a unified framework for egocentric motion
    understanding that learns current- and next-motion narration jointly
    with future body-motion and egocentric-video prediction. Future trajectories provide complementary physical and visual supervision during training, while narration requires only observed wearable inputs at inference.

    \item We extend a pretrained UMM to wearable sensing by integrating pose and IMU streams through sensor-extended MaPE. EgoAhead uses a continuous motion representation instead of discrete tokens, encoding observed motion with a dedicated encoder and predicting future trajectories via flow matching in a causal pose VAE latent space.

    \item On Nymeria, EgoAhead with a 3B language backbone achieves the
    strongest results among the methods evaluated under the same protocol on current- and next-motion narration as well as 3D motion forecasting, and it outperforms baselines in zero-shot evaluation on Ego-Exo4D. Ablations and representation analyses confirm that future-video and future-pose supervision each improve anticipation, with further gains from GRPO post-training.
\end{itemize}

\section{Related Work and Background}
\label{sec:related}

\subsection{Egocentric Motion Understanding and Anticipation}
\label{sec:related_egomotion}
Nymeria provides 300 hours of in-the-wild egocentric recordings with synchronized full-body motion capture and language narrations~\citep{nymeria24, nymeriaplus26}. Leveraging these rich multimodal resources, EgoLM~\citep{EgoLM} represents body motion with discrete tokens and combines it with egocentric video and wearable signals for narration, trained jointly with current motion tracking, while Ego4o~\citep{Ego4o} introduces part-aware motion tokens and links motion reconstruction with language understanding. Together, these works demonstrate the value of combining visual and
wearable motion signals to capture behavioral cues that egocentric
vision alone could miss. Motion--language models outside the egocentric setting are discussed in Appendix~\ref{app:related_motion_language}.

For anticipation, AntGPT and PALM use language-based reasoning over
observed context to predict future action-category
sequences~\citep{AntGPT,PALM}. EgoAgent~\citep{EgoAgent} predicts future body motion together with latent features of the future view, and UniEgoMotion~\citep{UniEgoMotion} unifies egocentric motion reconstruction, forecasting, and generation; neither outputs language. Ego3DLM~\citep{Ego3DLM} jointly models past and future pose trajectories together with textual descriptions, conditioned on semantic 3D scene features. EgoAhead narrates the next motion from observed wearable inputs alone.

\subsection{Unified Multimodal Understanding and Generation} \label{sec:related_umm} Unified multimodal models (UMMs) combine understanding and generation within a shared architecture. Representative designs train a single transformer with both autoregressive language modeling and diffusion objectives~\citep{Transfusion, Showo}, or decouple the visual pathways for understanding and generation to reduce interference between the two~\citep{Janus}. Unified modeling has also been extended from images to human motion~\citep{MotionGPT3, LLaMo}. We further discuss representative UMM architectures and their applications in Appendix~\ref{app:related_unified_architectures}. However, existing unified motion--language models primarily model text and body motion, while general UMMs do not explicitly incorporate the wearable pose and inertial streams central to egocentric behavior understanding. We choose LANCE~\citep{Lance} as the backbone of EgoAhead because it supports understanding and generation for both images and videos in a lightweight 3B model, with interleaved multimodal context and decoupled understanding and generation pathways, so that generation can supervise training and be skipped for narration at inference.
\subsection{Predictive Supervision for Egocentric Representations}
\label{sec:related_egorep}

Predictive objectives provide supervision beyond language annotations.
As shown by \citet{UMMSynergy}, shared task knowledge can support understanding--generation transfer. Further discussion of predictive supervision in visual representation learning, embodied control, and video reasoning appears in Appendix~\ref{app:related_predictive_objectives}.

Egocentric generative models explicitly couple body kinematics with visual
dynamics, but typically operate in controlled synthesis settings.
PEVA~\citep{PEVA} and EgoControl~\citep{EgoControl} generate video from
supplied future body trajectories, while EgoTwin~\citep{EgoTwin}
co-generates motion and video from an initial state and an intended-action
description. These controlled configurations synthesize specified
behaviors instead of anticipating the wearer’s next action. EgoAhead brings predictive supervision to egocentric behavior understanding by jointly forecasting future body motion and egocentric video from observed inputs alone. Together, these targets provide complementary supervision for body dynamics and their visual consequences, strengthening future motion narration.
\begin{figure*}[t]
    \centering
    \includegraphics[width=0.93\linewidth]{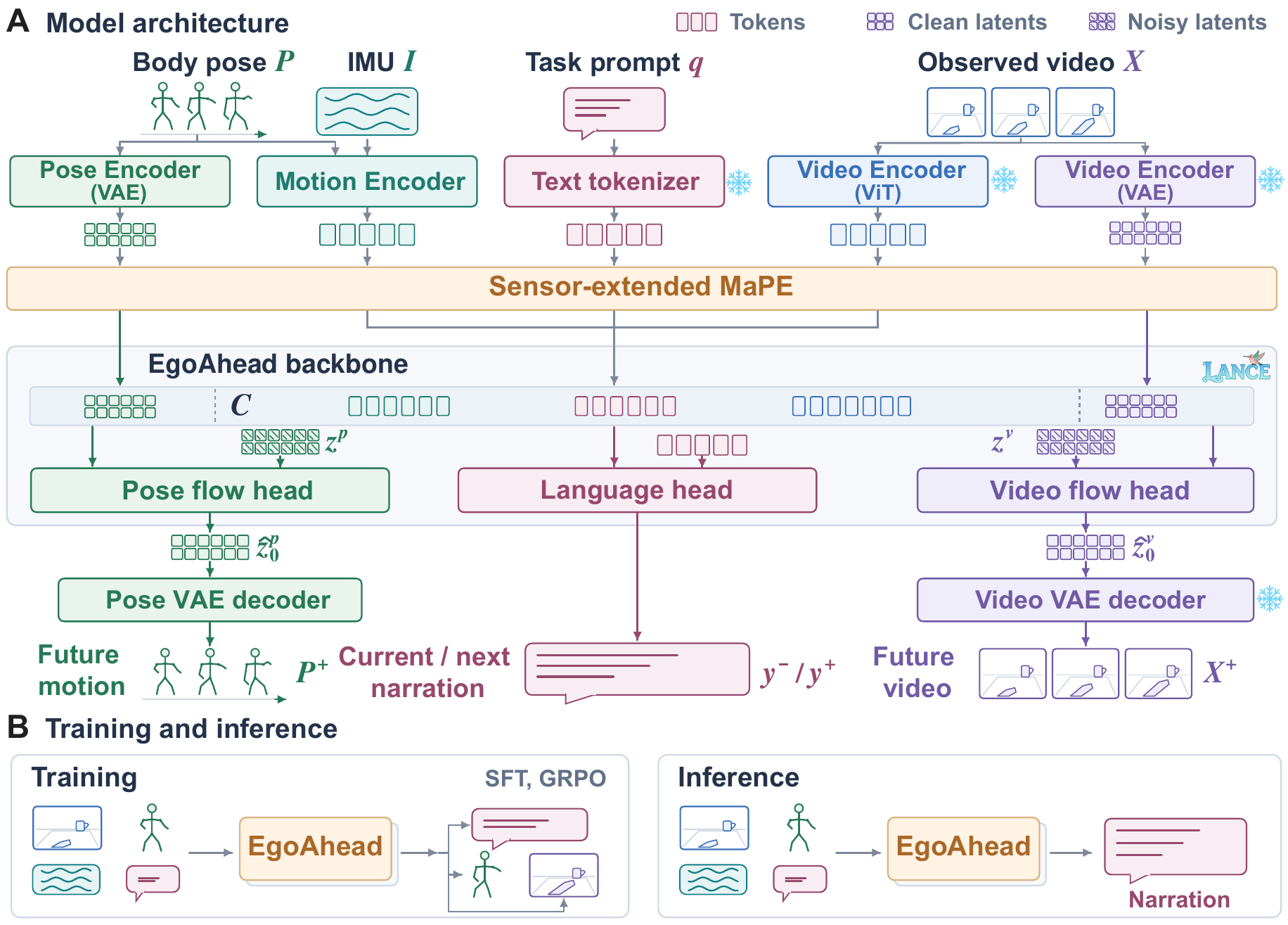}
        \caption{\textbf{EgoAhead architecture and training--inference workflow.} (A) Motion, text, and video representations are aligned using sensor-extended MaPE and processed by a shared backbone. The observed context $C$ contains motion-encoder, prompt, and ViT tokens; the clean VAE latents of the observed pose and video clip are added for pose and video prediction only. The hatched tokens entering the pose and video flow heads denote noisy future latents $z^p_\tau$ and $z^v_\tau$. Flow predictions yield estimates or samples of future latents $\widehat{z}^p_0$ and $\widehat{z}^v_0$ for decoding. \textcolor{snowblue}{\faSnowflake} indicates modules frozen during training. (B) Training supervises narration, future motion, and future video; narration inference bypasses future generation.}
    \label{fig:overview}
\end{figure*}

\section{Methods}
\label{sec:methods}

EgoAhead jointly trains current- and next-motion narration with future
body-motion and egocentric video prediction. The two future targets
provide complementary supervision: pose captures body dynamics, while
video captures changes in viewpoint and interactions with the environment.
We combine this predictive training with structured wearable encoding
and multimodal GRPO post-training.

\subsection{Overview}
\label{sec:problem}

Let $t_0$ denote the endpoint of the observed context. The inputs $O=(X,P,I)$ comprise
egocentric video, body pose, and inertial measurement unit (IMU)
signals available through $t_0$. A text task prompt $q$ selects
current- or next-motion narration, generated using the same
language head. Nymeria annotates each recording as consecutive atomic actions of about five seconds. The current reference $y^-$ is the text of the annotation ending at $t_0$, and the next reference $y^+$ is the text of the annotation starting at $t_0$ in the same recording.

In addition to narration, EgoAhead predicts future motion and video.
The recorded future targets $P^+$ and $X^+$ cover a fixed
prediction window, nominally $[t_0,t_0+2\,\mathrm{s}]$,
at matching recorded timestamps, which spans the beginning of the next action.
Each flow pathway predicts its corresponding future modality from
observed inputs.

EgoAhead extends LANCE's unified architecture and video-generation
framework~\citep{Lance} with a wearable motion encoder, sensor-extended MaPE,
and future-pose prediction. Figure~\ref{fig:overview}A summarizes
the architecture. A pretrained motion encoder, a text tokenizer, and a pretrained ViT produce
tokens from the observed inputs and task prompt. Sensor-extended MaPE
assigns rotary coordinates to these tokens, and we denote the resulting
observed conditioning sequence by $C$. Video prediction additionally
includes VAE tokens from the observed clip. The language head generates narration,
while the flow heads predict latents decoded into future motion and video.
Future-prediction losses supervise flow velocities in the pose and video latent spaces,
alongside narration supervision
(Section~\ref{sec:objectives}). These losses train the shared
representation used for narration. Figure~\ref{fig:overview}B shows
the training and inference workflow; narration inference bypasses
the video VAE and future sampling.

\subsection{Multimodal Encoding}
\label{sec:sensor}

\paragraph{Video and text.}
We follow LANCE's visual pathways for understanding and
generation~\citep{Lance}. The pretrained ViT encodes the observed
frames as semantic visual tokens. The text tokenizer and embedding
layer represent the task prompt. For video prediction, a frozen
video VAE is also used to encode the observed clip as additional
conditioning tokens.

\paragraph{Pose and inertial features.}
We encode the observed body and head motion with a pretrained motion encoder.
Its input covers the five seconds before $t_0$ at 30 frames per second: the
full-body pose (pelvis position and orientation and 22 pelvis-relative joints)
together with head kinematics from the glasses, namely open-loop visual--inertial
odometry (position, orientation, linear and angular velocity) and raw IMU
acceleration and angular rate. A causal transformer groups the sequence into
25 temporal tokens at 5\,Hz. We pretrain the encoder on the training split with
a contrastive loss between its pooled tokens and sentence embeddings of the
current-motion narration, together with regression of future pose latents
(Section~\ref{sec:objectives}), and then freeze it. A trainable MLP connector
with modality embedding, layer normalization, and dropout maps its tokens to
the backbone width. Architecture and feature details are provided in
Appendix~\ref{app:encoding_details}.

\paragraph{Sensor-extended MaPE.}
Modality-aware rotary positional encoding (MaPE) assigns each visual token three rotary coordinates corresponding to time and its two-dimensional image location~\citep{Lance}. We extend the same coordinate format to sensor tokens and derive their temporal coordinate from the recorded timestamp. For a sensor token $k$ with timestamp $\tau_k$ relative to $t_0$, we assign
\begin{equation}
\rho^s_k = \bigl(o + \operatorname{round}((\tau_k-\tau_0)/u),\; b_h^s,\; b_w-1\bigr),
\label{eq:sensor_mape}
\end{equation}
where $\tau_0$ is the timestamp of the first observed ViT frame group, $u$ is the spacing between ViT frame groups, and $o$ is the temporal coordinate of that first group. Each sensor stream $s$ uses its own constant second coordinate $b_h^s$, and the third coordinate lies one column outside the image grid, so sensor coordinates never coincide with those of visual patches. Sensor and video tokens recorded at the same time therefore share a temporal coordinate, even though the motion context (five seconds) is longer than the observed video clip (about two seconds). Future-pose tokens follow the same rule at their target timestamps.

\subsection{Joint Narration and Future Prediction}
\label{sec:objectives}

\paragraph{Narration supervision.}
Each training example contains observed inputs $\mathcal O$, a text task prompt $q$, and the corresponding reference narration $y=(y_1,\ldots,y_{|y|})$. Let $\mathcal D_{\mathrm{text}}$ denote the narration training set. The language head is trained with teacher-forced cross-entropy, $\mathcal{L}_{\mathrm{text}}$, defined in
Appendix~\ref{app:narration_objective}. The task prompt indicates whether
the requested output is current- or next-motion narration, and $y$
provides the corresponding reference.

\paragraph{Future pose and video prediction.}
We model future body motion and egocentric video in continuous latent
spaces using conditional flow matching~\citep{FlowMatching}. The recorded
future targets are encoded separately from the observed context $C$:
\begin{equation}
z_0^p = E_p(P^+),
\qquad
z_0^v = E_v(X^+).
\end{equation}
Here, $E_v$ is the frozen video VAE encoder. For pose, $E_p$ is the encoder of a separately trained causal one-dimensional pose VAE, which compresses 30\,fps body motion into 32-channel latents at 3\,Hz. The target $z_0^p$ is the posterior mean of the six latents covering $[t_0,t_0+2\,\mathrm{s}]$, whitened with training-set statistics. The encoded future trajectories serve as supervision targets and are
not included in the observed conditioning $C$. Pose prediction is additionally conditioned on the pose-VAE latents of the observed past and on head odometry.

Each future modality $m\in\{p,v\}$ is trained with a conditional flow-matching loss $\mathcal{L}_m$, in which a velocity field $v^m_\theta$ conditioned on $C$ is regressed on linearly interpolated noisy targets; the objective, the noise-level sampling schedule, and pose-generation details are given in Appendix~\ref{app:flow_details}. The subscript $0$ denotes the noise-free endpoint of the flow, distinct
from the observation time $t_0$. Future pose is predicted by LANCE's generation pathway, adapted with low-rank updates that are active only on pose tokens. At generation time, each flow pathway starts from Gaussian noise and
integrates the flow noise level from $\tau=1$ to $\tau=0$ before the frozen VAE decoders map the resulting
latent to future motion or video.

\paragraph{Information flow.}
All tasks condition on the observed multimodal inputs and task prompt.
Video prediction additionally receives VAE tokens from the observed clip.
During training, noisy future-target tokens enter their respective
prediction branches. Attention masks prevent observed-context and
narration tokens from attending to these future-target tokens, while
prediction tokens can attend to the observed context. Future-prediction
losses therefore supervise the shared representation without exposing
future observations to the language pathway. At inference, both current-
and next-motion narrations are generated directly from observed inputs.

\subsection{Two-Stage Training}
\label{sec:training}

Training proceeds in two stages. Stage 1 jointly optimizes narration and future pose/video prediction from the same observed inputs. Stage 2 applies multimodal GRPO to sampled narration, pose, and video outputs using modality-specific rewards. Figure~\ref{fig:overview}B summarizes this workflow.

\paragraph{Stage 1: supervised joint training.}
We jointly optimize narration and future pose and video prediction:
\begin{equation}
\mathcal{L}_{\mathrm{SFT}}
=
\lambda_t\mathcal{L}_{\mathrm{text}}
+
\lambda_p\mathcal{L}_{p}
+
\lambda_v\mathcal{L}_{v}.
\label{eq:sft}
\end{equation}
We set $\lambda_t=\lambda_p=\lambda_v=1$, with each active
loss normalized over its valid elements before weighting.
We train low-rank updates to the LANCE understanding pathway~\citep{LoRA}, the motion-encoder connector, and the future-pose prediction pathway, while the backbone weights, the pretrained visual encoders, the motion encoder, and the pose and video VAEs remain frozen. Because the prediction branches attend to shared trainable backbone states, their gradients update the same LoRA parameters used by the narration pathway.

\paragraph{Stage 2: multimodal GRPO.}
For the same observed example and task prompt, the rollout policy samples
a group of $G$ candidates for each output modality (narration, pose, and video). Each candidate is scored by the
rewards of its modality, and its advantage is its reward relative to the other candidates in the group.
The narration reward is based on the cosine similarity between
EmbeddingGemma~2~\citep{EmbeddingGemma2} embeddings of the candidate and the reference, a text encoder distinct
from those used by the evaluation metrics. The pose rewards
are the negative position, velocity, and endpoint errors of the decoded trajectory, and the video reward is the
negative latent-prediction error. We optimize a clipped policy objective with KL regularization toward the
frozen stage-1 reference policy. The full rewards, the advantage, and the objective are given in Appendix~\ref{app:grpo_details}.

\subsection{Narration-Only Inference}
\label{sec:inference}

At inference, the task instruction specifies whether the model generates current- or next-motion narration from the observed video, pose, and IMU context. The language head decodes autoregressively without running the video or pose VAE or sampling future pose or video latents. Narration therefore incurs no future-generation step at inference.
\section{Experiments}
\label{sec:results}

\subsection{Experimental Setup}
\label{sec:experimental_setup}

\paragraph{Baselines.}
We compare EgoAhead with existing egocentric motion-narration methods, including EgoLM~\citep{EgoLM}, Ego4o~\citep{Ego4o}, and Ego3DLM~\citep{Ego3DLM}, as well as Qwen3.5-4B~\citep{qwen35} as a general MLLM baseline. While EgoLM, Ego4o, and Ego3DLM incorporate wearable motion signals alongside video (with Ego3DLM additionally conditioning on precomputed 3D scene features), Qwen3.5-4B uses only vision and language inputs, without pose or IMU signals.

\paragraph{EgoAhead model variants.}
All variants use the same observed video, pose, IMU, and task prompts and are initialized with LANCE~\citep{Lance} backbone weights. During SFT, all models are
trained on both current- and next-motion narration. \textit{Narration-only}
uses only the narration objective; \textit{+video} additionally predicts
future video; and \textit{+video+pose} further adds future-pose prediction. Each SFT variant is post-trained with GRPO, giving \textit{Narration-only+GRPO}, \textit{+video+GRPO}, and
\textit{+video+pose+GRPO} (Full EgoAhead).

\paragraph{Evaluation protocols.}
We evaluate on Nymeria~\citep{nymeria24,nymeriaplus26} under two protocols.
\emph{(i) Ego3DLM split.} For a direct comparison on a common benchmark, all methods are trained and evaluated on the released train/test split of Ego3DLM~\citep{Ego3DLM}, which covers about 8\% of the full Nymeria data. We train and evaluate EgoAhead, Ego4o, and Qwen3.5-4B on this split, run Ego3DLM's released checkpoint on the same test set, and take EgoLM's scores reported on this split by~\citet{Ego3DLM} as no public code or checkpoint is available.
\emph{(ii) Full Nymeria.} To evaluate scaling to broader scenes and ablate model components, we use the full
Nymeria dataset. Following~\citet{Ego3DLM}, we partition
recording locations into training and held-out sets at a 4:1 ratio such that all held-out windows come from
locations and participants unseen during training. Current-motion narration is evaluated on all held-out windows (Appendix~\ref{app:current_motion_full}). Next-motion narration tests anticipation, so we evaluate it where the upcoming action differs from the ongoing one: following the static and dynamic activity categories of Ego3DLM~\citep{Ego3DLM}, we use held-out windows from dynamic activities whose next-motion reference differs from the current-motion reference (Appendix~\ref{app:ablation_stats}). The Ego3DLM-split models and the full-Nymeria models are evaluated on the same windows. Both protocols follow the reference definitions in Section~\ref{sec:problem}, with metric details in Appendix~\ref{app:evaluation_metrics}.

\subsection{Wearable Motion Input and Pose Representation}
\label{sec:motion_representation}

\paragraph{Motion input.}
In Nymeria, each participant wears a motion-capture suit, Project Aria glasses, and two
wristbands, which record full-body pose and inertial signals in sync with the egocentric video. We take the
full-body pose and IMU signals from the five seconds before $t_0$ as motion input. Other compared methods also
take their motion inputs from these recordings, as detailed in Appendix~\ref{app:motion_inputs}.

\begin{figure*}[t]
    \centering
    \includegraphics[width=0.85\linewidth]{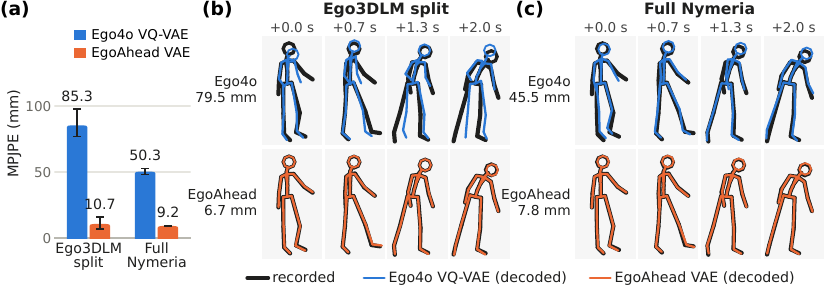}
    \caption{\textbf{Comparison of pose reconstruction.} (a) Reconstruction error on held-out
    windows. (b, c) Recorded and decoded pose of one held-out window for each training split.}
    \label{fig:pose_representation}
\end{figure*}

\paragraph{Pose representation.}
Prior motion-language models typically discretize body motion with a VQ-VAE~\citep{VQVAE}, where
quantization error limits kinematic fidelity. EgoAhead instead models motion in the continuous latent space of a
causal pose VAE. Despite using a lower-dimensional pose representation than Ego4o (75 versus 263 dimensions per
frame), our pose VAE achieves much lower reconstruction MPJPE on identical held-out windows
than the Ego4o VQ-VAE trained on the same split (Figure~\ref{fig:pose_representation}), providing the backbone with
high-precision kinematic targets during predictive training.

\subsection{EgoAhead outperforms existing methods on motion narration}
\label{sec:narration_results}

\paragraph{Current-motion narration.}
EgoAhead achieves the best performance across all current-motion narration metrics in
Table~\ref{tab:narration_results}, where all methods are evaluated on the
Ego3DLM split. Among the baselines, Ego4o is the strongest overall, ranking second on all four metrics. EgoAhead improves over Ego4o by 9.43 BLEU-1 and 3.82 SBERT points despite using a smaller 3B language backbone than Ego4o's
LLaVA-7B~\citep{Ego4o}, and also outperforms Ego3DLM without relying on precomputed 3D
scene features.

\paragraph{Next-motion narration.}
As both EgoAhead and Ego3DLM support future motion narration, we compare them alongside Qwen3.5-4B trained for the next-motion task (Table~\ref{tab:narration_results}, bottom). EgoAhead achieves the best performance across all metrics, showing consistent improvements over Ego3DLM and Qwen3.5-4B.

\paragraph{Future-motion prediction.}
Both Ego3DLM and EgoAhead predict future body motion, and we compare the two models on this task in
Table~\ref{tab:pose_comparison}. Over a two-second horizon, EgoAhead obtains lower error on all four
forecasting metrics, cutting single-sample APE roughly in half relative to Ego3DLM (84.25 vs.\ 165.41\,mm). The same margin holds when both
models select the best of three samples, demonstrating more accurate motion forecasting from observed wearable inputs alone. Future-video prediction is reported in
Appendix~\ref{app:future_prediction}, and a qualitative example of the predicted video, pose, and narration is shown in Appendix~\ref{app:future_video_qualitative}.
\label{sec:forecasting_results}

\paragraph{Impact of the motion input.}
EgoLM and Ego3DLM require only three-point tracking of the head and wrists, a lighter motion input than the full-body pose of EgoAhead. To examine whether the advantage of EgoAhead comes from this richer input, we further evaluate EgoAhead and Ego3DLM with their motion inputs removed. Without any motion input, EgoAhead still outperforms Ego3DLM on both narration tasks (Appendix~\ref{app:no_motion_input}), indicating that its advantage is not explained by the pose input alone.

\paragraph{Zero-shot transfer to Ego-Exo4D.}
To test generalization beyond Nymeria and narration from video alone, we evaluate EgoAhead zero-shot on Ego-Exo4D~\citep{EgoExo4D}, a separate dataset of skilled activities such as cooking, bike repair, music, dance, and sports. With the egocentric video as its only input, EgoAhead outperforms Qwen3.5-4B and Ego3DLM with three-point tracking, all trained on the same split, on every metric for both current- and next-motion narration (Appendix~\ref{app:egoexo}), showing that it transfers to unseen activities and environments.

\begin{table}[t]
\centering
\small
\setlength{\tabcolsep}{4pt}
\caption{\textbf{Current- and next-motion narration on the Ego3DLM split.}
$^\dagger$: reported in the Ego3DLM paper on the same split. Scores are multiplied by 100.}
\label{tab:narration_results}
{\resizebox{\linewidth}{!}{%
\begin{tabular}{@{}lrrrr@{}}
\toprule
Model & BLEU-1 & BLEU-4 & ROUGE-L & SBERT\\
\midrule
\multicolumn{5}{l}{\textit{Current motion}} \\
EgoLM$^\dagger$ & 30.02 & 6.49 & 26.42 & 59.00 \\
Ego3DLM & 34.07 & 9.13 & 31.28 & 64.68 \\
Ego4o & 36.16 & 12.80 & 38.03 & 74.67 \\
Qwen3.5-4B & 34.60 & 11.34 & 36.04 & 71.17 \\
\textbf{EgoAhead} & \textbf{45.59} & \textbf{16.30} & \textbf{41.45} & \textbf{78.49} \\
\midrule
\multicolumn{5}{l}{\textit{Next motion}} \\
Ego3DLM & 34.00 & 8.13 & 30.29 & 64.59 \\
Qwen3.5-4B & 33.78 & 11.18 & 35.33 & 70.02 \\
\textbf{EgoAhead} & \textbf{44.89} & \textbf{16.13} & \textbf{40.00} & \textbf{77.11} \\
\bottomrule
\end{tabular}}}
\end{table}

\begin{table}[t]
\centering
\small
\setlength{\tabcolsep}{4pt}
\caption{\textbf{Future-motion prediction on the Ego3DLM split.}
Errors in mm over a two-second horizon on the same test windows (lower is better).}
\label{tab:pose_comparison}
{\resizebox{\linewidth}{!}{%
\begin{tabular}{@{}llrrrr@{}}
\toprule
Model & Samples & APE & JPE & ADE & FDE \\
\midrule
Ego3DLM & 1 & 165.41 & 299.90 & 243.79 & 423.11 \\
\textbf{EgoAhead} & 1 & \textbf{84.25} & \textbf{157.05} & \textbf{160.45} & \textbf{325.44} \\
\midrule
Ego3DLM & best of 3 & 155.02 & 231.86 & 173.71 & 298.58 \\
\textbf{EgoAhead} & best of 3 & \textbf{73.97} & \textbf{119.45} & \textbf{118.59} & \textbf{240.84} \\
\bottomrule
\end{tabular}}}
\end{table}

\subsection{Predictive Supervision and GRPO Improve Next-Motion Narration}
\label{sec:joint_supervision}

\begin{table*}[t]
\centering
\footnotesize
\setlength{\tabcolsep}{4pt}
\renewcommand{\arraystretch}{0.9}
\caption{\textbf{Effect of predictive supervision and GRPO on next-motion narration (full
Nymeria).} Scores are multiplied by 100.}
\label{tab:joint_supervision}
{\begin{tabular}{@{}lrrrrr@{}}
\toprule
Model & BLEU-1 & BLEU-4 & ROUGE-L & SBERT & BERTScore F1 \\
\midrule
\multicolumn{6}{@{}l}{\textbf{Trained on the Ego3DLM split}} \\
\quad Ego3DLM
& 32.43 & 5.82 & 27.54 & 60.99 & 9.22 \\
\quad Qwen3.5-4B
& 32.39 & 7.44 & 31.40 & 65.41 & 16.58 \\
\quad EgoAhead
& \textbf{37.89} & \textbf{10.43} & \textbf{35.26} & \textbf{71.45} & \textbf{22.22} \\
\midrule
\multicolumn{6}{@{}l}{\textbf{Trained on full Nymeria}} \\
\quad Qwen3.5-4B
& 30.82 & 8.24 & 33.39 & 65.71 & 20.21 \\
\multicolumn{6}{@{}l}{\quad \textit{EgoAhead, supervised joint training (SFT)}} \\
\qquad Narration-only
& 38.98 & 11.10 & 35.91 & 73.55 & 25.13 \\
\qquad +video
& 41.07 & 11.92 & 36.54 & 73.58 & 25.96 \\
\qquad +video+pose
& 41.73 & 12.24 & 36.93 & 74.13 & 27.00 \\
\multicolumn{6}{@{}l}{\quad \textit{EgoAhead, with GRPO post-training}} \\
\qquad Narration-only+GRPO
& 39.65 & 11.39 & 36.35 & 74.09 & 26.17 \\
\qquad +video+GRPO
& 40.67 & 11.94 & 36.70 & 74.60 & 27.25 \\
\qquad \textbf{+video+pose+GRPO (Full EgoAhead)}
& \textbf{43.45} & \textbf{13.10} & \textbf{37.56} & \textbf{75.12} & \textbf{28.57} \\
\bottomrule
\end{tabular}}
\end{table*}

Table~\ref{tab:joint_supervision} reports next-motion narration at action transitions on the full Nymeria held-out benchmark. On this broader set of unseen scenes and participants, EgoAhead trained on the Ego3DLM split still outperforms Ego3DLM and Qwen3.5-4B on every metric (Table~\ref{tab:joint_supervision}, top). Scaling training to the full Nymeria dataset yields further gains, bringing EgoAhead to 43.45 BLEU-1 and 75.12 SBERT, ahead of Qwen3.5-4B trained on the same windows (Table~\ref{tab:joint_supervision}, bottom). To isolate what drives these gains, we ablate predictive supervision and GRPO post-training under identical inputs, backbones, narration targets, and decoding settings.

\paragraph{Future video and pose prediction strengthen narration.}
Supervising the model to predict future video improves all five next-motion metrics (BLEU-1, BLEU-4, ROUGE-L, SBERT, and BERTScore F1) over \textit{Narration-only}, and adding future-pose prediction raises every metric further. By contrast, current-motion narration remains comparable across the three variants, both before and after GRPO (Appendix~\ref{app:current_motion_full}). This difference is expected: ongoing actions are directly visible in the observed inputs, whereas anticipating the next action requires inferring how the wearer's behavior will unfold. Learning to forecast the upcoming egocentric video and body motion therefore provides complementary cues for describing what the wearer will do next.

\paragraph{GRPO post-training provides additional gains across variants.}
Post-training each SFT checkpoint with the corresponding GRPO improves BLEU-4, ROUGE-L, SBERT, and BERTScore F1 for every variant while preserving their relative ranking (Table~\ref{tab:joint_supervision}), and the paired differences in BERTScore F1 are significant (Appendix~\ref{app:ablation_stats}). Combining both predictive objectives with GRPO yields the strongest model overall, with Full EgoAhead leading on every next-motion metric. GRPO also raises BLEU-1 and SBERT on current-motion narration for every variant (Appendix~\ref{app:current_motion_full}). We also ablate the multimodal reward against a narration-only reward for GRPO in Appendix~\ref{app:grpo_reward} and find that the multimodal reward improves next-motion narration over the narration-only reward on all metrics.

\subsection{How Predictive Supervision and GRPO Shape Narration}
\label{sec:representation_analysis}

\paragraph{Predictive supervision improves precision and GRPO improves coverage.}
Relative to \textit{Narration-only}, \textit{+video+pose} increases next-motion BERTScore
precision from 31.40 to 34.83 (Appendix~\ref{app:ablation_stats}).
Predictive supervision therefore improves agreement with the reference.
GRPO post-training in turn increases BERTScore recall for every variant, so Full EgoAhead achieves the highest
next-motion precision, recall, and F1.

\paragraph{Predictive supervision changes the backbone representation more than GRPO.}
We compare final-prompt-token representations across transformer layers using linear CKA, where higher values indicate more similar representation geometry (Appendix~\ref{app:cka}, Figure~\ref{fig:cka_appendix}). Changing the predictive supervision of an SFT variant
shifts the representation most strongly in the early layers, whereas the same model after GRPO
remains closely aligned with its SFT initialization. Predictive supervision thus reshapes the multimodal representation to capture future dynamics, while GRPO largely preserves that representation as it refines narration.
\section{Discussions}
\label{sec:discuss}

We present EgoAhead, a unified multimodal model trained jointly for motion narration and future video and pose prediction. To our knowledge, EgoAhead is the first model to combine language narration with future egocentric-video and body-motion prediction from observed wearable inputs alone, and the first to show that both forms of predictive supervision improve next-motion narration without requiring generation at inference. On Nymeria, EgoAhead achieves the strongest results among the compared methods on both current- and next-motion narration with a compact 3B backbone. Controlled ablations on the full Nymeria show that future-video and future-pose supervision each improve next-motion narration, and GRPO post-training adds further gains.

\paragraph{Limitations.} EgoAhead has several limitations. First, although the future video and pose pathways learn meaningful predictions, their generation quality can be further improved. Since these pathways mainly serve as auxiliary supervision, stronger motion or video generative models may provide richer training signals for narration. Second, EgoAhead uses a relatively compact 3B language backbone, within the scale of recent smartphone-oriented models, but deployment on more resource-constrained wearable devices would still benefit from more efficient visual encoding, model compression, and lower-precision inference. Third, EgoAhead takes the full-body pose as input during training. While it still outperforms the baselines when only the egocentric video is available (Appendix~\ref{app:egoexo}), training with three-point tracking of the head and wrists would further support end-to-end use in AR and XR settings.

\paragraph{Future work.}
A natural extension is to incorporate additional wearable modalities
into egocentric motion understanding. Audio, gaze, and other physiological
signals could provide complementary cues about the
environment, user attention, and physical state beyond vision and body
motion. Another promising direction is personalized adaptation at test time.
The current model processes each observation using fixed model
parameters and a local context window, while a deployed wearable
assistant could continuously accumulate information about an individual
user. This could be achieved through test-time adaptation or training
that updates the model from new observations, or through an
agentic memory mechanism that stores and retrieves relevant past
activities, interactions, and behavioral patterns without modifying
model parameters. Both approaches could capture recurring routines and
user-specific behavior over longer time scales, enabling increasingly
personalized motion understanding and anticipation.
 
{
    \small
    \bibliographystyle{ieeenat_fullname}
    \bibliography{main}
}

\clearpage
\maketitlesupplementary
\appendix

\section{Additional Related Work}
\label{app:related_work}

\subsection{Motion--Language Modeling}
\label{app:related_motion_language}

Prior motion--language modeling largely focuses on mapping isolated 3D skeleton sequences to text.
Early work aligns a motion latent space with the CLIP embedding space~\citep{MotionCLIP} or addresses
bidirectional motion--text translation with tokenized motion~\citep{TM2T}, and T2M-GPT~\citep{T2M-GPT}
generates motion from text by pairing a VQ-VAE motion tokenizer with an autoregressive transformer.
Recent frameworks cast motion understanding and synthesis as unified sequence modeling within pretrained
language models~\citep{MotionGPT,AvatarGPT}. MotionGPT~\citep{MotionGPT} treats 3D motion tokens as an
additional modality for captioning and temporal generation, AvatarGPT~\citep{AvatarGPT} instruction-tunes
an LLM across understanding and planning tasks, MotionChain~\citep{MotionChain} extends this formulation
to multi-turn conversational motion control, and MotionLLM~\citep{MotionLLM} models motion sequences and
videos jointly for behavior understanding.

Two properties of this line of work are relevant to EgoAhead. First, most of these models discretize
motion into tokens with a VQ-VAE~\citep{VQVAE} so that a language model can read and write it, a practice
that EgoLM~\citep{EgoLM} and Ego4o~\citep{Ego4o} carry over to egocentric narration; EgoAhead instead
keeps the motion representation continuous (Section~\ref{sec:motion_representation}). Second, these
methods operate predominantly on isolated third-person kinematic trajectories, different from the
egocentric visual context and sensor streams inherent to wearable devices, which is the setting of
Section~\ref{sec:related_egomotion}.

\subsection{Unified Multimodal Architectures}
\label{app:related_unified_architectures}

Transfusion~\citep{Transfusion} couples autoregressive language modeling
with continuous visual denoising, Show-o~\citep{Showo} combines language
modeling with discrete diffusion, and Janus~\citep{Janus} separates visual
pathways for understanding and generation to reduce representational
interference. More recently, unified modeling has extended beyond images
to human motion. MotionGPT3~\citep{MotionGPT3} uses coupled language and
motion streams with diffusion-based motion generation, while
LLaMo~\citep{LLaMo} integrates continuous motion generation into an
autoregressive language model through flow matching. These methods
connect language with body motion, but do not jointly model how that
motion changes the wearer's first-person visual experience.

\subsection{Predictive Supervision Across Tasks}
\label{app:related_predictive_objectives}

In visual representation learning, V-JEPA~\citep{VJEPA} predicts masked
spatiotemporal features, while UniMRG~\citep{UniMRG} and GAS~\citep{GAS} use auxiliary
generation objectives to improve visual understanding without
additional inference computation. Similar principles appear in embodied control:
UVA~\citep{UVA} and Fast-WAM~\citep{FastWAM} co-train on future video
and action trajectories, allowing downstream policies to benefit from
predictive dynamics without the latency of runtime video generation.

In video reasoning, forecasting downstream events has emerged as an
effective supervisory signal for learning temporal dynamics.
NEP~\citep{NEP} forecasts textual summaries of future events from past
frames, VANS~\citep{VANS} couples vision--language reasoning with video
diffusion via reinforcement learning, and Future-L1~\citep{Future-L1}
interleaves latent visual spans within language reasoning traces.
EgoAhead shares similar ideas while also introducing body motion
prediction and egocentric perception.

\section{Additional Method Details}
\label{app:methods}

\subsection{Sampling and Encoding Settings}
\label{app:encoding_details}

\paragraph{Video sampling and future alignment.}
The observed video is a single 25-frame clip covering approximately two seconds before $t_0$, encoded by the
pretrained ViT for every task and additionally by the frozen video VAE for future-video prediction. The future
video target comprises 25 recorded frames spanning the nominal interval $[t_0,t_0+2\,\mathrm{s}]$ on the 15-fps
camera clock (an effective sampling rate of approximately 12\,fps). The future pose target
covers the same two-second interval at 30\,fps.

\paragraph{Motion encoder.}
The motion encoder operates on the five seconds preceding $t_0$, sampled at 30\,fps, and receives
the body pose and head motion signals of each frame. The sequence is divided into causal six-frame patches, which
are projected into 25 tokens at 5\,Hz and processed by a six-layer transformer of width 512, so that every token
depends only on past observations. The encoder is pretrained on the training split as described in
Section~\ref{sec:sensor} and kept frozen thereafter, and a trainable connector maps its tokens into the embedding
space of the backbone.

\paragraph{Pose VAE.}
Future pose is represented in the latent space of a causal one-dimensional KL-regularized VAE,
which is trained separately and kept frozen. The VAE compresses 30-fps body motion by a factor of ten into
32-channel latents at 3\,Hz, and the latents are whitened with training-set statistics. Because the encoder is
causal, latents of the observed past depend strictly on frames prior to $t_0$. The six latents spanning
$[t_0,t_0+2\,\mathrm{s}]$ serve as the prediction target, while the preceding latents, together with head
odometry, condition the pose-generation pathway. Predicted latents are decoded into body motion by the frozen VAE
decoder. For each evaluation protocol, the motion encoder and the pose VAE are trained on that
protocol's training split only.

\paragraph{Observed coordinates.}
In Equation~(\ref{eq:sensor_mape}), $\tau_0$ is the timestamp of the first observed ViT frame
group and $u=0.081$\,s is the spacing between consecutive groups. Motion-encoder tokens are placed at their 5\,Hz
timestamps and future-pose tokens at the timestamps of their target latents, so that sensor and visual tokens
recorded at the same time share a temporal coordinate.

\subsection{Narration Objective}
\label{app:narration_objective}

The language head is trained with teacher-forced cross-entropy:
\begin{equation}
\mathcal{L}_{\mathrm{text}}
=
-\mathbb{E}_{(\mathcal{O},q,y)\sim\mathcal{D}_{\mathrm{text}}}
\left[
\frac{1}{|y|}\sum_{j=1}^{|y|}
\log p_\theta(y_j\mid y_{<j},\mathcal{O},q)
\right],
\label{eq:text_loss}
\end{equation}
where $j$ indexes narration tokens, $|y|$ is the target length, and
$y_{<j}$ denotes the preceding tokens.

\subsection{Flow Sampling and Pose Generation}
\label{app:flow_details}

\paragraph{Flow-matching objective.}
For modality $m\in\{p,v\}$, given Gaussian noise
$\epsilon_m\sim\mathcal{N}(0,I)$ and flow noise level
$\tau\sim p_m(\tau)$, we construct
\begin{equation}
\begin{aligned}
z^m_\tau
&= (1-\tau)z^m_0+\tau\epsilon_m,\\
\mathcal{L}_{m}
&= \mathbb{E}\left[
\frac{1}{d_m}
\left\|
v^m_\theta(z^m_\tau,\tau,C)
-(\epsilon_m-z^m_0)
\right\|_2^2
\right],
\end{aligned}
\label{eq:flow_loss}
\end{equation}
where $v^m_\theta$ predicts the flow velocity and $d_m$ is the number of valid scalar elements in the corresponding target latent. Here, $\tau$ denotes the flow noise level, not physical recording time. The predicted flow field gives an estimate of the noise-free target
latent:
\begin{equation}
\widehat{z}^{m}_{0}
=
z^m_\tau-\tau v^m_\theta(z^m_\tau,\tau,C),
\qquad m\in\{p,v\}.
\label{eq:clean_estimate}
\end{equation}

\paragraph{Noise-level sampling.}
We sample $\tau$ from a shifted logistic-normal distribution:
for $a\sim\mathcal{N}(0,1)$ and $u=\operatorname{sigmoid}(a)$,
\begin{equation}
\tau =
\frac{s_m u}{1+(s_m-1)u},
\label{eq:flow_time}
\end{equation}
with modality-specific shifts $s_v=4$ for video and $s_p=1$
for pose. The latter recovers the unshifted logistic-normal
distribution.

\paragraph{Pose generation.}
The low-rank updates of the pose pathway have rank 64 and are applied only to pose tokens. During training, the
six target latents of each example are noised with eight independent noise samples.

\subsection{Multimodal GRPO Objective}
\label{app:grpo_details}

For the same observed example and task prompt, the rollout policy samples
a group of $G$ candidates for each output modality; we use $G=4$ in our
experiments. Let $i=1,\ldots,G$ index candidates and
$m\in\{n,p,v\}$ denote narration, pose, and video.

For reward component $r\in\mathcal{K}_m$, let $r^m_{ir}$ be the score
of candidate $i$ and $\mu^m_r$ its mean within the candidate group.
We center each component within the group and normalize it using a
fixed scale $\sigma^m_r$ calibrated from training examples. The
modality-specific advantage is
\begin{equation}
A_i^m
=
\sum_{r\in\mathcal{K}_m}
\omega_r^m
\frac{r^m_{ir}-\mu^m_r}{\sigma^m_r},
\qquad
\omega_r^m\geq0,
\qquad
\sum_{r\in\mathcal{K}_m}\omega_r^m=1.
\label{eq:advantage}
\end{equation}
Narration is scored by the cosine similarity between EmbeddingGemma~2~\citep{EmbeddingGemma2}
embeddings of the candidate and the reference, and by chrF++~\citep{chrFpp}, a character
$n$-gram overlap score; the two standardized narration rewards are averaged. Current-motion narrations are
compared with current-motion references and next-motion narrations with next-motion references. Pose is scored
using negative decoded position, velocity, and endpoint errors, computed on trajectories
decoded by the frozen pose VAE, and we average the three standardized pose rewards. Video is scored using
negative latent-prediction MSE. Pose and video are evaluated against their fixed-horizon future targets. Each
modality therefore retains its own credit signal while jointly updating the shared model.

For narration, each generated token is treated as one policy action. For pose and video, each stochastic latent transition in the flow sampler is treated as one policy action. Let
$u^m_{i,s}$ denote the sampled token or transition at step $s$, and
$h^m_{i,s}$ its preceding token or sampling history. We define
\begin{equation}
R^m_{i,s}(\theta)
=
\frac{
\pi^m_\theta
\left(
u^m_{i,s}
\mid
h^m_{i,s},\mathcal{O},q
\right)
}{
\pi^m_{\mathrm{old}}
\left(
u^m_{i,s}
\mid
h^m_{i,s},\mathcal{O},q
\right)
},
\label{eq:ratio}
\end{equation}
where narration uses token probabilities and pose/video use Gaussian
transition densities from stochastic flow sampling~\citep{DanceGRPO}.

Writing
$\ell_\delta(R,A)=
\min\{RA,\operatorname{clip}(R,1-\delta,1+\delta)A\}$,
we optimize
\begin{equation}
\mathcal{J}_{\mathrm{GRPO}}
=
\mathbb{E}
\left[
\frac{1}{G}
\sum_{i=1}^{G}
\sum_{m\in\{n,p,v\}}
\frac{\eta_m}{Z_m}
\sum_{s\in\mathcal{S}_i^m}
\ell_\delta
\left(
R^m_{i,s},
A_i^m
\right)
\right]
-
\beta\mathcal{D}_{\mathrm{KL}},
\label{eq:grpo}
\end{equation}
where $\eta_m$ weights the objective for modality $m$.
In the three-branch GRPO formulation, the modality-specific objectives
have equal coefficients $\eta_n=\eta_p=\eta_v=1/3$.
For narration, $\mathcal{S}_i^n$ contains the generated token positions,
with a fixed normalization of $Z_n=128$. For pose and video, each
objective uses one sampled stochastic transition per update, giving
$Z_p=Z_v=1$. The KL term regularizes each branch toward the frozen
stage-1 reference policy. The rollout policy $\pi_{\mathrm{old}}$ is
the policy that generated the current candidate group.

\section{Additional Experimental Details}
\label{app:experimental_details}

\subsection{Narration Target Construction}
\label{app:target_construction}

Each example is anchored at the start time $t_0$ of an atomic-action
annotation, whose text provides the next-motion reference $y^+$.
The current-motion reference $y^-$ is the text of the annotation that ends at $t_0$ in the same recording. As in Ego3DLM~\citep{Ego3DLM}, each example thus pairs an observed segment with the annotated action that follows it. Observed pose
and inertial inputs cover $[t_0-5\,\mathrm{s},t_0]$, while aligned
future pose and video targets span the nominal interval
$[t_0,t_0+2\,\mathrm{s}]$.

\subsection{Motion Inputs of the Compared Methods}
\label{app:motion_inputs}

All compared methods take their motion inputs from the Nymeria recordings. EgoLM and Ego3DLM
take three-point tracking of the head and both wrists. Ego4o takes body-worn inertial signals and maps them to
motion tokens whose codebook is learned on 263-dimensional full-body motion features per frame, comprising joint
positions, rotations, velocities, and foot contacts. EgoAhead encodes the body pose into 75 dimensions per frame,
namely the pelvis position and orientation and 22 pelvis-relative joint positions, together with the head
inertial signals from the glasses. Its pose representation is therefore more compact than that of Ego4o and
contains no joint rotations, velocities, or contact labels. Qwen3.5-4B takes no motion input.

\subsection{Training Settings}
\label{app:training_settings}

\paragraph{Supervised fine-tuning.}
All EgoAhead variants are initialized from the pretrained LANCE backbone~\citep{Lance} together with our
pretrained motion encoder and pose VAE, and use
both current- and next-motion narration targets. We use rank-64
LoRA~\citep{LoRA} with scaling 128, dropout 0.05, a learning rate of
$2\times10^{-5}$, and 500 warmup steps, and train for three epochs. The variants differ in whether
future-video and future-pose objectives supplement narration.

\paragraph{Multimodal post-training.}
GRPO post-training uses a learning rate of $10^{-6}$, and each update is paired with current- and next-motion prompts. Each update
samples four candidates per output modality for the same observed
example. Narration sampling uses temperature 0.9 and a maximum of
128 new tokens. Pose and video use 12 stochastic flow steps with noise
strength 0.3, with one transition sampled per update for each flow
pathway. The policy-ratio clipping parameter is 0.2 and the reference-KL
coefficient is 0.01. Rewards and modality-specific advantages follow
Section~\ref{sec:training}~\citep{DeepSeekMath,DanceGRPO}.
We update the backbone LoRA weights and future-pose interface while
keeping the observed-input encoders and pose/video codecs frozen.
Both SFT and post-training use current- and next-motion references.

\subsection{Evaluation Metrics}
\label{app:evaluation_metrics}

Each narration task is evaluated on the held-out windows of the two protocols in
Section~\ref{sec:experimental_setup}. For EgoLM~\citep{EgoLM}, we report the scores published in the Ego3DLM
paper~\citep{Ego3DLM} on the same split; all other methods are evaluated under our unified metric pipeline.
Lexical agreement is measured with BLEU and ROUGE-L, while semantic alignment is measured with SBERT and
BERTScore. All narration scores are multiplied by 100. Higher narration scores, PSNR, and global SSIM are
better; lower motion error and video MSE are better.

\paragraph{BLEU-1 and BLEU-4.}
BLEU computes corpus-level modified $n$-gram precision $p_n$ (clipping candidate $n$-gram counts by reference
counts) with a brevity penalty for candidate length $c$ and reference length $r$~\citep{BLEU}:
\begin{equation}
\begin{aligned}
\mathrm{BLEU}_{N}
={}&
\exp\left(\min\left(0,1-\frac{r}{c}\right)\right)\\
&\cdot\exp\left(\frac{1}{N}\sum_{n=1}^{N}\log p_n\right),
\quad N\in\{1,4\}.
\end{aligned}
\label{eq:eval_bleu}
\end{equation}
BLEU-1 captures unigram overlap, whereas BLEU-4 weights contiguous multi-word phrasing up to 4-grams.

\paragraph{ROUGE-L.}
ROUGE-L computes the F-measure derived from the longest common subsequence between candidate and reference
narrations~\citep{ROUGE}, capturing ordered word overlap without requiring strict $n$-gram contiguity.

\paragraph{SBERT similarity.}
Sentence-BERT embeds each narration using \texttt{all-mpnet-base-v2} and evaluates whole-sentence semantic
similarity via cosine similarity~\citep{SBERT}:
\begin{equation}
\mathrm{SBERT}(\widehat y,y)
=
\frac{e(\widehat y)^{\mathsf T}e(y)}
{\|e(\widehat y)\|_2\|e(y)\|_2}.
\label{eq:eval_sbert}
\end{equation}

\paragraph{BERTScore precision, recall, and F1.}
BERTScore aligns contextual token embeddings between candidate and reference narrations using \texttt{RoBERTa-large}
weighted by corpus-calibrated inverse document frequency (IDF)~\citep{BERTScore}. Precision measures how closely
generated tokens match the reference, recall measures how thoroughly reference tokens are covered, and F1 is
their per-example harmonic mean. Following the official implementation, each component $s$ is rescaled against
its baseline $b_s$ prior to corpus aggregation:
\begin{equation}
\widetilde s=\frac{s-b_s}{1-b_s}.
\label{eq:eval_bertscore_rescaling}
\end{equation}
Because baseline rescaling is applied per example before averaging, the reported corpus F1 is the mean of
rescaled per-example F1 scores, not the harmonic mean of the corpus-mean precision and recall.

\paragraph{Motion prediction.}
Pelvis-relative mean per-joint position error (MPJPE, in mm) averages the Euclidean distance between predicted
and recorded 3D joints at matching timestamps after aligning each pose to its own pelvis, without scale fitting
or Procrustes alignment:
\begin{equation}
\mathrm{MPJPE}
=
\frac{1}{FJ}
\sum_{f=1}^{F}\sum_{j=1}^{J}
\|\widehat p_{f,j}-p_{f,j}\|_2,
\label{eq:eval_mpjpe}
\end{equation}
across $F$ future frames and $J$ joints.

For direct comparison with Ego3DLM in Table~\ref{tab:pose_comparison}, we follow its two-second
forecasting protocol: APE measures mean joint error after aligning head positions, JPE measures mean joint error
in the world frame, and ADE and FDE measure head trajectory error averaged across the horizon and at the final
frame, respectively. Under best-of-three evaluation, three trajectories are sampled per window and the sample
minimizing JPE is selected for both methods.

\paragraph{Video prediction.}
Pixel fidelity over the 25 predicted frames is evaluated via MSE and per-window Peak Signal-to-Noise Ratio:
\begin{equation}
\mathrm{PSNR}
=
10\log_{10}\left(\frac{L^2}{\mathrm{MSE}}\right),
\label{eq:eval_psnr}
\end{equation}
where $L$ is the pixel value range. Structural agreement is measured with \emph{global SSIM}~\citep{SSIM},
computed from whole-frame luminance, contrast, and covariance at aligned resolution.

\subsection{Additional Ablation Results on Full Nymeria}
\label{app:ablation_stats}

\paragraph{Action-transition windows.}
Next-motion narration is evaluated at action transitions, where the upcoming action differs from the ongoing one.
The evaluation windows are the transitions in
held-out recordings of dynamic activities at which the SBERT cosine similarity between the current and next
reference narrations falls below 0.88, which gives 7,297 action-transition windows. The models trained on the Ego3DLM split follow its official training split. For a fair comparison,
Table~\ref{tab:joint_supervision} therefore evaluates all models on the 6,187 of these windows whose recordings
share no participant or location with that training split, so that every model is compared on the same test
data. Table~\ref{tab:joint_supervision_all} reports Qwen3.5-4B and the EgoAhead variants trained on full Nymeria on
all held-out action-transition windows.

\begin{table*}[t]
\centering
\small
\setlength{\tabcolsep}{4pt}
\caption{\textbf{Next-motion narration on all held-out action-transition windows (full Nymeria).} Scores are multiplied by
100.}
\label{tab:joint_supervision_all}
{\begin{tabular}{@{}lrrrrr@{}}
\toprule
Model & BLEU-1 & BLEU-4 & ROUGE-L & SBERT & BERTScore F1 \\
\midrule
Qwen3.5-4B
& 30.83 & 8.44 & 33.81 & 66.36 & 20.63 \\
\midrule
\multicolumn{6}{@{}l}{\textit{EgoAhead, supervised joint training (SFT)}} \\
\quad Narration-only
& 39.29 & 11.37 & 36.27 & 73.93 & 25.48 \\
\quad +video
& 41.57 & 12.27 & 36.98 & 73.99 & 26.41 \\
\quad +video+pose
& 42.29 & 12.59 & 37.35 & 74.50 & 27.48 \\
\multicolumn{6}{@{}l}{\textit{EgoAhead, with GRPO post-training}} \\
\quad Narration-only+GRPO
& 39.94 & 11.66 & 36.72 & 74.43 & 26.54 \\
\quad +video+GRPO
& 41.09 & 12.24 & 37.09 & 74.90 & 27.66 \\
\quad \textbf{+video+pose+GRPO (Full EgoAhead)}
& \textbf{43.35} & \textbf{13.23} & \textbf{37.94} & \textbf{75.41} & \textbf{28.99} \\
\bottomrule
\end{tabular}}
\end{table*}

\begin{table*}[t]
\centering
\small
\setlength{\tabcolsep}{4pt}
\caption{\textbf{Current-motion narration (full Nymeria).} Scores are
multiplied by 100.}
\label{tab:current_motion_full}
{\begin{tabular}{@{}lrrrrr@{}}
\toprule
Model & BLEU-1 & BLEU-4 & ROUGE-L & SBERT & BERTScore F1 \\
\midrule
Qwen3.5-4B
& 33.51 & 10.62 & 36.18 & 69.62 & 23.87 \\
\midrule
\multicolumn{6}{@{}l}{\textit{EgoAhead, supervised joint training (SFT)}} \\
\quad Narration-only
& 46.65 & 17.24 & 42.31 & 78.52 & 35.25 \\
\quad +video
& 46.47 & 17.03 & 42.16 & 78.28 & 34.82 \\
\quad +video+pose
& 46.61 & 17.13 & 42.17 & 78.43 & 35.12 \\
\multicolumn{6}{@{}l}{\textit{EgoAhead, with GRPO post-training}} \\
\quad Narration-only+GRPO
& 47.06 & \textbf{17.45} & \textbf{42.52} & 78.74 & \textbf{35.64} \\
\quad +video+GRPO
& \textbf{47.72} & 17.40 & 42.21 & 78.71 & 34.97 \\
\quad +video+pose+GRPO
& 47.29 & 17.11 & 41.99 & \textbf{79.20} & 34.94 \\
\bottomrule
\end{tabular}}
\end{table*}

\paragraph{Current-motion narration.}
\label{app:current_motion_full}
Table~\ref{tab:current_motion_full} reports current-motion narration across all 31,692 held-out
windows on full Nymeria that have an annotated preceding action, next to the next-motion results of
Table~\ref{tab:joint_supervision_all}. In contrast to next-motion narration, future-video and future-pose supervision do not improve
current-motion narration: all three SFT variants achieve comparable
accuracy (within 0.43 points across all metrics), with \textit{Narration-only} marginally ahead. This is expected, since ongoing actions are directly observable in the
input video and sensor streams and describing them does not require forecasting what will happen next. The benefit of
predictive supervision therefore appears on next-motion narration, where the model must anticipate the upcoming action. Applying GRPO post-training further improves BLEU-1 and SBERT
for every variant, with \textit{+video+pose+GRPO} achieving the highest SBERT similarity (79.20).

\paragraph{BERTScore components.}
Table~\ref{tab:bertscore_components} reports BERTScore precision and recall on the same windows.

\begin{table}[t]
\centering
\small
\setlength{\tabcolsep}{3pt}
\caption{\textbf{BERTScore components for next-motion narration (full Nymeria).} Scores are multiplied by 100; P
and R are BERTScore precision and recall.}
\label{tab:bertscore_components}
{\begin{tabular}{@{}lrrr@{}}
\toprule
Model & F1 & P & R \\
\midrule
\multicolumn{4}{@{}l}{\textit{Supervised joint training (SFT)}} \\
\quad Narration-only & 25.48 & 31.40 & 19.81 \\
\quad +video & 26.41 & 34.00 & 19.18 \\
\quad +video+pose & 27.48 & 34.83 & 20.47 \\
\multicolumn{4}{@{}l}{\textit{With GRPO post-training}} \\
\quad Narration-only+GRPO & 26.54 & 32.10 & 21.21 \\
\quad +video+GRPO & 27.66 & 34.10 & 21.50 \\
\quad \textbf{+video+pose+GRPO (Full EgoAhead)} & \textbf{28.99} & \textbf{36.33} & \textbf{21.96} \\
\bottomrule
\end{tabular}}
\end{table}

\paragraph{Statistical reliability.}
Table~\ref{tab:ablation_stats} reports paired differences in next-motion BERTScore F1 from
Table~\ref{tab:joint_supervision_all} alongside 95\% confidence intervals obtained via paired bootstrap resampling
over held-out recordings. Every incremental gain remains positive with 95\%
confidence intervals excluding zero.

\begin{table}[t]
\centering
\small
\setlength{\tabcolsep}{5pt}
\caption{\textbf{Paired differences in next-motion BERTScore F1 (full Nymeria).} Differences
are in points on the windows of Table~\ref{tab:joint_supervision_all}, with 95\% confidence intervals.}
\label{tab:ablation_stats}
{\begin{tabular}{@{}lr@{}}
\toprule
Comparison & Difference \\
\midrule
\multicolumn{2}{l}{\textit{Predictive supervision (SFT)}} \\
+video vs.\ Narration-only & 0.94 [0.66, 1.21] \\
+video+pose vs.\ +video & 1.07 [0.76, 1.38] \\
\midrule
\multicolumn{2}{l}{\textit{Predictive supervision (after GRPO)}} \\
+video+GRPO vs.\ Narration-only+GRPO & 1.12 [0.89, 1.40] \\
Full EgoAhead vs.\ Narration-only+GRPO & 2.45 [2.19, 2.80] \\
\midrule
\multicolumn{2}{l}{\textit{GRPO vs.\ its SFT model}} \\
Narration-only & 1.06 [0.87, 1.27] \\
+video & 1.25 [0.90, 1.61] \\
+video+pose & 1.51 [1.15, 1.87] \\
\bottomrule
\end{tabular}}
\end{table}

\paragraph{GRPO reward.}
\label{app:grpo_reward}
Table~\ref{tab:grpo_reward} compares four GRPO rewards, all starting from the \textit{+video+pose} SFT checkpoint: the
narration reward alone, the narration reward combined with a reward on either the predicted future pose or the
predicted future video, and the multimodal reward used by Full EgoAhead, which also rewards the predicted future video
and pose. Adding either the pose or the video reward improves on the narration reward alone, and the multimodal reward gives the highest scores on all five metrics, indicating that rewarding the predicted future
video and pose complements the narration reward during post-training.

\begin{table}[t]
\centering
\footnotesize
\setlength{\tabcolsep}{3pt}
\caption{\textbf{GRPO reward ablation for next-motion narration (full Nymeria).} All rows start from the
\textit{+video+pose} SFT checkpoint. Scores are multiplied by 100.}
\label{tab:grpo_reward}
\resizebox{\linewidth}{!}{%
\begin{tabular}{@{}lrrrrr@{}}
\toprule
GRPO reward & BLEU-1 & BLEU-4 & ROUGE-L & SBERT & \begin{tabular}[b]{@{}r@{}}BERTScore\\F1\end{tabular} \\
\midrule
Narration only & 41.66 & 12.54 & 37.30 & 74.98 & 28.00 \\
Narration + pose & 42.71 & 12.95 & 37.62 & 75.24 & 28.39 \\
Narration + video & 43.23 & 13.20 & 37.64 & 75.12 & 28.60 \\
\begin{tabular}[t]{@{}l@{}}Multimodal\\(Full EgoAhead)\end{tabular} & \textbf{43.35} & \textbf{13.23} & \textbf{37.94} & \textbf{75.41} & \textbf{28.99} \\
\bottomrule
\end{tabular}}
\end{table}

\subsection{Representation Similarity Analysis}
\label{app:cka}

\paragraph{Protocol.}
We analyze representational similarity across training variants using linear centered kernel
alignment (CKA)~\citep{CKA} on 2{,}000 held-out windows sampled from 153 recordings under identical task prompts.
At each of the 36 transformer blocks of the LANCE backbone, we extract the hidden state of the final prompt
token immediately preceding narration generation, yielding an $N\times d$ activation matrix per layer, and
compute column-centered linear $\mathrm{CKA}(X_l, Y_l)$. Row-shuffled permutation controls yield CKA below 0.015
at every layer, and subtracting each recording's mean representation reproduces the same layer-wise trajectory,
confirming that the profiles reflect task representations, not recording identity.

\begin{figure*}[t]
    \centering
    \includegraphics[width=\linewidth]{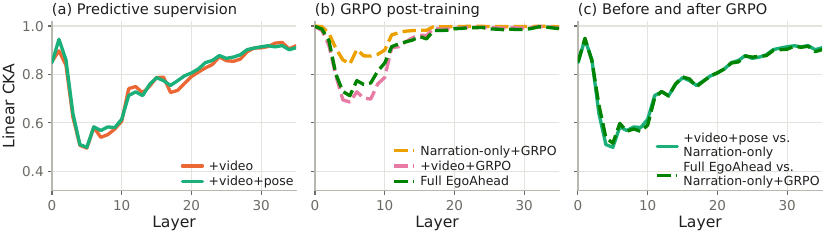}
    \caption{\textbf{Per-layer linear CKA across training variants and stages.} (a) \textit{+video} and
    \textit{+video+pose} compared with \textit{Narration-only}. (b) Each GRPO model compared with its SFT model.
    (c) \textit{+video+pose} compared with \textit{Narration-only} before GRPO (solid) and after GRPO (dashed).}
    \label{fig:cka_appendix}
\end{figure*}

\paragraph{Results.}
Figure~\ref{fig:cka_appendix} shows layer-wise CKA curves across training variants and stages. Varying the
predictive supervision objective during SFT produces larger representational divergence in early-to-middle
layers (minimum CKA of 0.50--0.60 at layer~5) before converging to 0.90--0.95 over the final ten layers (panel a). In
contrast, each GRPO model stays closer to its SFT checkpoint than the SFT variants are to one another at every
layer (reaching 0.99 CKA over the final ten layers; panel b), while preserving the representational separation introduced by predictive
supervision (\textit{+video+pose+GRPO} vs.\ \textit{Narration-only+GRPO}, 0.90 CKA in late layers; panel c).

\subsection{Future Motion and Video Prediction}
\label{app:future_prediction}

\paragraph{Future motion prediction.}
On the Ego3DLM split, EgoAhead achieves 74.24\,mm pelvis-relative MPJPE over the two-second
horizon with a single sample and outperforms Ego3DLM across all four forecasting metrics
(Table~\ref{tab:pose_comparison}). On full Nymeria, \textit{+video+pose} reaches 63.5\,mm MPJPE on held-out
test data.

\paragraph{Future video prediction.}
We evaluate future video generation on held-out test data (25 frames per window) using
30 flow-matching steps, with generated frames aligned to the reference resolution prior to scoring. Incorporating future-video supervision substantially improves visual forecasting over
\textit{Narration-only} (Table~\ref{tab:video_prediction}), raising PSNR from 9.51 to 14.77\,dB and global SSIM
from 0.182 to 0.585. Adding future-pose supervision and GRPO post-training retains comparable video quality, with
Full EgoAhead achieving the lowest MSE and highest PSNR.

\begin{table}
\centering
\small
\setlength{\tabcolsep}{6pt}
\caption{\textbf{Future-video prediction on held-out test data.}
Lower MSE and higher PSNR/global SSIM are better.}
\label{tab:video_prediction}
{\begin{tabular}{@{}lrrr@{}}
\toprule
Model & MSE & PSNR (dB) & Global SSIM \\
\midrule
Narration-only
& 0.1311 & 9.51 & 0.182 \\
+video
& 0.0438 & 14.77 & \textbf{0.585} \\
+video+pose
& 0.0425 & 14.76 & 0.566 \\
\textbf{Full EgoAhead}
& \textbf{0.0412} & \textbf{14.89} & 0.570 \\
\bottomrule
\end{tabular}}
\end{table}

\subsection{Qualitative Example of Future Prediction}
\label{app:future_video_qualitative}

\begin{figure*}[t]
    \centering
    \includegraphics[width=0.78\linewidth]
    {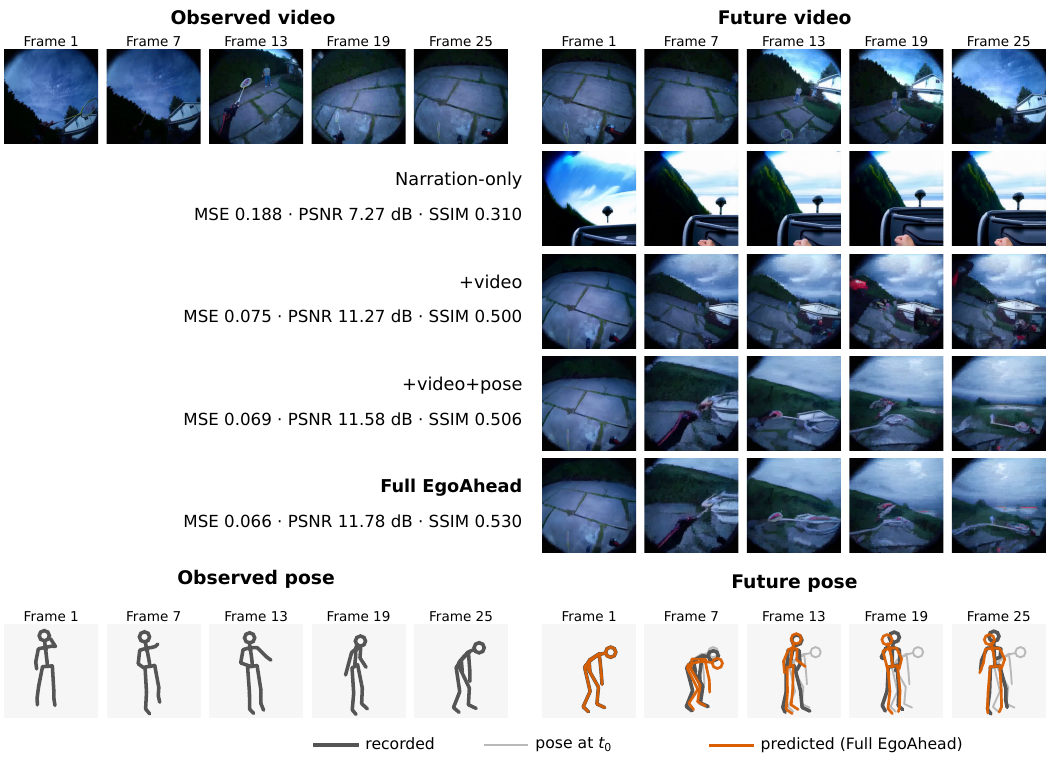}
    \caption{\textbf{Qualitative future-video and future-pose prediction.}
    Five frames are shown from the observed past and
    future windows, with the future reference and predictions evaluated
    at matching frame indices. The corresponding MSE, PSNR, and global SSIM for each predicted
    sequence are shown on the left. The bottom row shows the observed pose and the future pose predicted by Full
    EgoAhead together with the recorded pose. Future-video supervision
    improves scene-consistent prediction, while pose supervision and GRPO post-training preserve and further refine the predicted continuation.}
    \label{fig:future_video_qualitative}
\end{figure*}

Figure~\ref{fig:future_video_qualitative} and Table~\ref{tab:qualitative_narration} illustrate future-video
and future-pose predictions and next-motion narrations on a held-out test sequence. Without future-video
supervision, \textit{Narration-only} suffers from severe visual drift (7.27\,dB PSNR) and its narration stops at
the shuttlecock pick-up, missing the serve. Adding future-video supervision (\textit{+video}) preserves the
backyard scene and egocentric viewpoint (11.27\,dB PSNR), though its narration repeats the pick-up. Incorporating
future-pose supervision (\textit{+video+pose}) further improves visual alignment (11.58\,dB PSNR) and captures
the throw and the racket hit, while Full EgoAhead achieves the highest visual fidelity (11.78\,dB PSNR) and
generates a more concise narration of the serve without extraneous actions. The future pose predicted by Full
EgoAhead follows the recorded motion as the wearer straightens up.

\begin{table*}[t]
\centering
\footnotesize
\caption{\textbf{Next-motion narrations for the qualitative example in
Figure~\ref{fig:future_video_qualitative}.}}
\label{tab:qualitative_narration}
\begin{tabular}{@{}lp{0.76\linewidth}@{}}
\toprule
Model & Next-motion narration \\
\midrule
Reference &
While playing badminton with her peer in the backyard, C is bent over, picking the shuttlecock on the ground with
her right hand, turns her body to the right with her right arm stretches forward as she releases the shuttlecock
from her right hand and smashes the shuttlecock with a racket held by her left hand. C then steps both of her feet
backwards and forwards while looking up at the shuttlecock and smashes it with a racket in her left hand \\

Narration-only &
C is standing in the backyard, holding the racket with her left hand while she bends over to pick up the
shuttlecock on the ground with her right hand. C then straightens up, turns to the right, and walks forward. \\

\textit{+video} &
C is standing in the backyard, then she bends over to pick up the shuttlecock on the ground with her right hand,
and then she straightens up while playing badminton with her peer. C then walks forward, and then she bends over
to pick up the shuttlecock on the ground with her right hand. \\

\textit{+video+pose} &
C is standing in the backyard with her body bent forward while holding the badminton racket with her left hand and
her right hand is holding the shuttlecock. C then straightens up her body and steps forward as she throws the
shuttlecock with her right hand, and then she steps forward and bends forward as she hits the shuttlecock with the
racket in her left hand. \\

\textbf{Full EgoAhead} &
\textbf{C is standing in the backyard with her body bent forward while holding the badminton racket with her left
hand and her right hand is holding the shuttlecock. C then straightens up her body and then steps forward as she
throws the shuttlecock with her right hand and then hits the shuttlecock with the racket in her left hand.} \\
\bottomrule
\end{tabular}
\end{table*}

\subsection{Zero-Shot Transfer to Ego-Exo4D}
\label{app:egoexo}

To test generalization beyond Nymeria, we evaluate EgoAhead zero-shot on Ego-Exo4D~\citep{EgoExo4D}, which captures skilled activities (such as cooking, bike repair, music, dance, sports, and health procedures) with Project Aria glasses alongside timestamped action descriptions. We sample 500 windows from 162 validation takes, pairing each observed clip with the most recent action description for current-motion narration and the following action description for next-motion narration. All models are trained on the Ego3DLM split and evaluated without fine-tuning. Because Ego-Exo4D lacks Nymeria's motion-capture suit, wristband sensors, and precomputed 3D scene features, this benchmark evaluates cross-dataset generalization under video-only perception: EgoAhead, Qwen3.5-4B, and Ego4o all operate strictly on egocentric visual inputs, while we evaluate Ego3DLM without tracking on all 500 windows.
For 200 windows across 78 takes, we also evaluate Ego3DLM with
three-point tracking reconstructed from the Aria closed-loop head
trajectory and wrist positions from Ego-Exo4D body keypoints.
Wrist positions come from automatic pose estimates for 175 windows
and manual annotations for 25 windows. As shown in Table~\ref{tab:egoexo}, EgoAhead outperforms the baselines on every metric for both current- and next-motion narration, including Ego3DLM with and without three-point tracking.

\begin{table*}[t]
\centering
\small
\setlength{\tabcolsep}{6.4pt}
\caption{\textbf{Zero-shot narration on Ego-Exo4D.} Scores are multiplied by 100. All models are trained on the
Ego3DLM split.}
\label{tab:egoexo}
\begin{tabular}{lcccccccc}
\toprule
& \multicolumn{4}{c}{Current motion} & \multicolumn{4}{c}{Next motion}\\
\cmidrule(lr){2-5}\cmidrule(lr){6-9}
Model & BLEU-1 & BLEU-4 & ROUGE-L & SBERT & BLEU-1 & BLEU-4 & ROUGE-L & SBERT\\
\midrule
\multicolumn{9}{l}{\textbf{All 500 windows}}\\
Ego3DLM (w/o tracking) & 11.61 & 0.77 & 11.95 & 27.75 & 13.13 & 0.80 & 20.57 & 42.21 \\
Ego4o & 12.39 & 1.45 & 22.18 & 54.57 & -- & -- & -- & -- \\
Qwen3.5-4B & 13.09 & 1.08 & 22.43 & 45.74 & 13.75 & 1.34 & 23.24 & 45.41 \\
\textbf{EgoAhead} & \textbf{17.75} & \textbf{3.92} & \textbf{28.36} & \textbf{57.26} & \textbf{17.78} & \textbf{3.43} & \textbf{28.54} & \textbf{58.31} \\
\midrule
\multicolumn{9}{l}{\textbf{Windows with three-point tracking}}\\
Ego3DLM (w/o tracking) & 11.77 & 1.02 & 11.25 & 26.86 & 13.17 & 0.77 & 20.12 & 40.83 \\
Ego3DLM (with tracking) & 12.23 & 0.67 & 17.38 & 40.06 & 12.06 & 0.49 & 19.77 & 44.56 \\
Ego4o & 13.20 & 1.37 & 22.96 & 55.18 & -- & -- & -- & -- \\
Qwen3.5-4B & 15.01 & 1.42 & 23.95 & 46.51 & 15.62 & 1.19 & 25.19 & 45.36 \\
\textbf{EgoAhead} & \textbf{19.70} & \textbf{5.07} & \textbf{29.62} & \textbf{60.52} & \textbf{19.76} & \textbf{3.91} & \textbf{31.23} & \textbf{61.69} \\
\bottomrule
\end{tabular}
\end{table*}

\begin{table*}[t]
\centering
\small
\setlength{\tabcolsep}{3.5pt}
\caption{\textbf{Narration without motion inputs on the Ego3DLM split of Nymeria.} Scores are multiplied by 100.}
\label{tab:no_motion_input}
\begin{tabular}{lcccccccc}
\toprule
& \multicolumn{4}{c}{Current motion} & \multicolumn{4}{c}{Next motion}\\
\cmidrule(lr){2-5}\cmidrule(lr){6-9}
Model & BLEU-1 & BLEU-4 & ROUGE-L & SBERT & BLEU-1 & BLEU-4 & ROUGE-L & SBERT\\
\midrule
Ego3DLM & 34.07 & 9.13 & 31.28 & 64.68 & 34.00 & 8.13 & 30.29 & 64.59 \\
\quad w/o three-point tracking & 24.54 & 5.97 & 20.93 & 47.19 & 31.35 & 6.95 & 27.46 & 60.61 \\
\quad w/o three-point tracking and 3D scene & 21.25 & 4.83 & 18.10 & 42.25 & 28.18 & 6.22 & 26.16 & 58.10 \\
\midrule
EgoAhead & 45.59 & 16.30 & 41.45 & 78.49 & 44.89 & 16.13 & 40.00 & 77.11 \\
\quad w/o pose and IMU & 32.96 & 11.18 & 39.23 & 74.67 & 33.06 & 10.75 & 37.96 & 74.61 \\
\bottomrule
\end{tabular}
\end{table*}

\subsection{Narration without Motion Inputs}
\label{app:no_motion_input}

EgoLM and Ego3DLM require only three-point tracking of the head and wrists as motion input, whereas EgoAhead takes
the full-body pose and IMU signals. To examine whether the advantage of EgoAhead comes from this richer motion input, we
evaluate EgoAhead and Ego3DLM on the Ego3DLM split of Nymeria with their motion inputs removed at inference, and
additionally remove the 3D scene features of Ego3DLM (Table~\ref{tab:no_motion_input}). Without any motion input,
EgoAhead outperforms Ego3DLM under the same removal on every metric for both current- and next-motion narration, and it
retains higher BLEU-4, ROUGE-L, and SBERT than Ego3DLM with its full input. The advantage of EgoAhead is therefore not
explained by its pose input alone.

\section{Ethics Statement}
\label{app:ethics}

This work uses the publicly released Nymeria dataset and does not involve new human-subject data collection. Nymeria contains egocentric recordings of daily human behavior and therefore raises important privacy considerations. According to the dataset documentation, consent for recording and data use was obtained from participants and property owners, the data were collected and stored in an anonymized manner, and faces and license plates were blurred before further processing and analysis. We use only the publicly released, de-identified data and do not attempt to identify or re-identify participants. The video, pose, and inertial data used in this work are released for non-commercial use under the CC BY-NC 4.0 license ~\citep{nymeria24}, and our use follows these terms. We additionally use the Ego-Exo4D dataset~\citep{EgoExo4D} for zero-shot evaluation only, under the Ego-Exo4D license agreements of its contributing institutions, which permit research use and prohibit redistribution. Our use follows these terms, and we neither redistribute the data nor attempt to identify participants.

More broadly, egocentric behavior understanding and anticipation can reveal sensitive information about a user's activities, routines, and environment. Deployment in wearable assistants could therefore introduce risks of unwanted monitoring or behavioral profiling. Future applications should prioritize privacy-preserving sensing, data minimization, transparent user consent and control, and careful evaluation across users and environments.

\end{document}